\documentclass{edm_article}
\usepackage{booktabs}
\usepackage{array}
\usepackage{amsmath}
\usepackage{graphicx}
\usepackage{url}
\newcommand{\pir}{PIR}
\newcommand{\mB}{\,mB}
\usepackage{capt-of}
\newcommand{\teaserblock}{%
\par\vspace{-0.6em}\noindent\includegraphics[width=\textwidth]{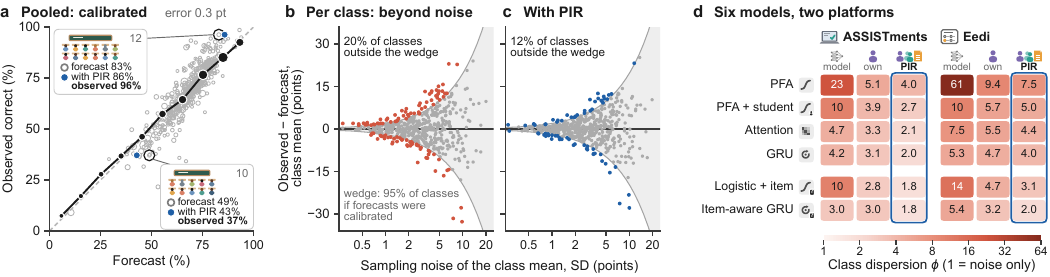}\par
\vspace{-0.5\baselineskip}%
\captionof{figure}{Calibrated on average, biased for the class. (a)~The item-aware GRU on ASSISTments 2012--13. Pooled over the 256,254 responses of TEST students, the binned forecasts lie on the diagonal (black; calibration error 0.3 points); the mean forecast and observed percent correct of its 547 classes with five or more evaluated students do not (circles, area by class size). Insets: of the classes with 10 to 24 evaluated students, the most under-forecast and the most over-forecast relative to sampling noise, one figure per student; the blue dot marks the class mean forecast with PIR. (b)~Each dot is a class: its observed minus forecast percent correct against the sampling noise of that mean. The wedge holds 95\% of classes when forecasts are calibrated; 20\% of classes lie outside. (c)~After peer-informed recalibration (PIR), 12\%. (d)~Class dispersion $\phi$ (Section~\ref{sec:setting}; 1 = sampling noise alone, white) of all six models on both platforms (laptop: online mathematics homework; card: multiple-choice diagnostic questions): as delivered, corrected with the student's own history only, and with PIR (framed), which adds the classmates and the content pools. Tiles name the model form (curve: logistic; loop: recurrent; grid: attention); a small badge marks an extra input: a person for the student's overall counts, a question mark for the identity of the exercise.}\label{fig:problem}%
\vspace{1.2em}}
\makeatletter
\let\edm@maketitle\@maketitle
\def\@maketitle{\edm@maketitle\teaserblock}
\makeatother
\begin{document}

\title{Calibrated on Average, Biased for the Class: Peer-Informed Recalibration of Knowledge-Tracing Forecasts}

\numberofauthors{3}
\author{
\alignauthor Diaoxuan (Nora) He\\
\affaddr{University of Debrecen}\\
\affaddr{Debrecen, Hungary}
\alignauthor Enqi Dai\\
\affaddr{Cornell University}\\
\affaddr{Ithaca, NY, USA}
\alignauthor Zeyu Lei\\
\affaddr{Univ.\ of Southern California}\\
\affaddr{Los Angeles, CA, USA}
}

\maketitle

\begin{abstract}
Knowledge-tracing models are called calibrated when their forecasts match outcomes over all responses pooled. We show that this hides errors that classmates share. For six model families on two platforms, forecasts that are calibrated in the pool are too high for some classes and too low for others: for a class working on one assignment in ASSISTments 2012--13, the forecast and the observed percent correct differ by 8.0--12.5 points where chance explains 6.5--7.2. We introduce peer-informed recalibration (PIR), a layer with seven coefficients on top of a frozen model. It corrects each forecast with the running forecast errors of the student, of the classmates, and of all students who met the same content. With the method and 97 directional predictions fixed in advance, PIR lowered the Brier score of every model on 2,803 untouched students and removed 63--91\% of the error covariance among classmates; all predictions held, and the gap per class and assignment fell to 6.7--7.5 points. Giving a class the evidence of another class of the same teacher erased the class gain, a flexible learner did not beat the seven coefficients, and models retrained with the peer statistics as inputs gained less than the layer. In a replication on Eedi, all 76 predictions fixed in advance held. Calibration should be reported for classes as well as for pooled responses, and it can be repaired after training at almost no cost.
\end{abstract}


\section{Introduction}
Knowledge-tracing models forecast whether a student will answer the next exercise correctly. The forecasts decide when a skill counts as mastered~\cite{corbett1995,pelanek2017mastery}, which exercise comes next~\cite{doroudi2019reward}, and what a teacher's dashboard reports about a class~\cite{holstein2018}. For these uses the probability itself matters and not only the ranking of responses. A teacher who is told that a class should get 70\% of an assignment right should see about 70\%.

Whether forecasts deserve that trust is almost always checked on all responses pooled together~\cite{pelanek2015,gervet2020,liu2022}. A pooled check cannot see errors that cancel between groups. Classmates share a teacher, a pace through the curriculum and the same assignments. If a model is too optimistic for one class and too pessimistic for the next, the pooled reliability diagram stays on the diagonal. The literature on multicalibration describes exactly this gap: a predictor that is calibrated overall may be miscalibrated on identifiable subgroups~\cite{hebertjohnson2018}. In education the subgroups that matter most are given by the institution: students and classes.

Figure~\ref{fig:problem} shows the gap on ASSISTments 2012--13 for the most accurate of six models. Pooled over 256,254 responses its calibration error is 0.3 percentage points. Per class the picture is different: 20\% of the 547 classes have a total forecast error beyond what calibrated forecasts produce in 5\% of classes. The predicted class average misses the observed one by 6.0--10.8 points (root mean square over classes, across the six models) where chance alone explains 4.6--4.9 points.

Errors that classmates share have a useful property: they can be seen before the next forecast is made. When part of a class has worked on a problem set, their results show whether the model is too optimistic for this class on this content. We turn this observation into \emph{peer-informed recalibration} (\pir{}). \pir{} leaves the knowledge-tracing model untouched. It corrects each forecast with the running forecast errors of three groups: the student, the classmates, and everyone who met the same content. The layer has seven coefficients and is fitted once on students the model has never seen.

This paper makes five contributions.
\begin{enumerate}\setlength{\itemsep}{1.5pt}\setlength{\parskip}{0pt}\setlength{\parsep}{0pt}
\item \textbf{A diagnosis.} Six model families, from Performance Factors Analysis to recurrent and attention models, are calibrated on pooled responses and miscalibrated for classes, on two platforms (Section~\ref{sec:problem}).
\item \textbf{A method.} \pir{} needs class rosters and the stream of scored responses, no retraining and no access to model internals (Section~\ref{sec:method}).
\item \textbf{A confirmatory test.} We fixed the method and 97 directional predictions before scoring 2,803 untouched students. All 97 held. \pir{} lowered the Brier score of every model, by 2.5 to 21.1 thousandths, and removed 63--91\% of the error covariance among classmates (Sections~\ref{sec:confirm}--\ref{sec:class}).
\item \textbf{Attempts to break the result.} Replacing a student's class by another class of the same teacher erases the class gain. A flexible learner on the same inputs does not beat the seven coefficients. Models retrained with peer statistics as inputs gain less than the layer adds. When every classmate supplies evidence the gain grows (Section~\ref{sec:checks}).
\item \textbf{A replication.} On a second platform, Eedi, with 30,001 pupils in 4,074 classes, all 76 predictions fixed in advance held. The correction improves accuracy for financially disadvantaged pupils as much as for their peers, but an optimism of about two points in their forecasts remains (Section~\ref{sec:eedi}).
\end{enumerate}

\section{Related Work}
\textbf{Knowledge tracing.} Bayesian Knowledge Tracing~\cite{corbett1995}, Learning Factors Analysis~\cite{cen2006} and Performance Factors Analysis~\cite{pavlik2009} were followed by recurrent~\cite{piech2015,xiong2016} and attention models~\cite{pandey2019,ghosh2020}; surveys list dozens of variants~\cite{pelanek2017,abdelrahman2023}. Careful comparisons found that well-specified logistic and item-response models remain competitive with deep ones~\cite{khajah2016,wilson2016,vie2019,gervet2020} and that evaluation protocols change conclusions~\cite{liu2022}. All of these comparisons rank models by accuracy on pooled responses. We take the models as given and ask what can be repaired after training.

\textbf{Calibration of student models.} Pel\'anek~\cite{pelanek2015} argued for reporting calibration next to AUC. The Brier score~\cite{brier1950} is a proper scoring rule~\cite{gneiting2007}: it rewards calibration and resolution together~\cite{degroot1983}. Calibration also decides what a fixed mastery threshold means, and one threshold does not suit every knowledge-tracing model~\cite{meng2026}. Post-hoc recalibration fits a monotone map from scores to probabilities on held-out data~\cite{niculescu2005}: a logistic map with intercept and slope~\cite{cox1958,platt1999}, isotonic regression~\cite{zadrozny2002} or Bayesian binning~\cite{naeini2015}; temperature scaling is its one-parameter form for neural networks~\cite{guo2017}. Such maps repair a global distortion of confidence but cannot move one class up and another down. Selective prediction lets a model abstain~\cite{mitton2025}. Closest to our work, Yan et al.~\cite{yan2026} learn a fixed offset per item from held-out responses. A fixed offset cannot follow a class, and on the item-aware models of this study it lowers accuracy (Section~\ref{sec:confirm}).

\textbf{Students, classes and peers.} Individualized variants of Bayesian Knowledge Tracing give each student own parameters~\cite{pardos2010,yudelson2013}. Wang and Beck~\cite{wang2013} found that knowing a student's class explained more than knowing the student, an early sign of the effect we measure. Long et al.~\cite{long2022} retrieve students with similar histories inside a neural model. \pir{} differs in three ways: it uses the roster instead of a learned similarity, it works on forecast errors instead of raw answers, and it is applied after training to any model. Multilevel models are the standard account of why classmates resemble each other~\cite{raudenbush2002}: a sizeable share of the variance in achievement lies between schools~\cite{hedges2007}, and teachers differ in their effects~\cite{nye2004}. Peer effects on achievement are a literature of their own~\cite{sacerdote2011}; we estimate no effect and use the results of classmates only as evidence about a forecast.

\textbf{Calibration within groups.} Calibration within groups is one of the standard fairness conditions for risk scores~\cite{kleinberg2017,pleiss2017}, and multicalibration asks for it on every identifiable subgroup~\cite{hebertjohnson2018}. Multiaccuracy reaches a weaker form by post-processing a black-box predictor~\cite{kim2019}, close in spirit to a layer on a frozen model. Studies of fairness in educational prediction compare model quality across demographic groups~\cite{baker2022,gardner2019}, and knowledge tracing can be inequitable when students learn at different rates~\cite{doroudi2019fair}. We apply the group view to the units of schooling and check demographic groups on the platform that records them. Our student- and class-level tests are sums of sequential forecast errors in the sense of Dawid's prequential analysis~\cite{dawid1984,seillier1993}.

\section{Data, Models and Protocol}
\label{sec:setting}
\subsection{Data}
Table~\ref{tab:data} lists the three data sets. In all of them a response is a student's first attempt at an exercise, scored correct or incorrect. \emph{ASSISTments 2009--10} (skill-builder release)~\cite{feng2009} was used to design the method. \emph{ASSISTments 2012--13}~\cite{heffernan2014} is one school year of a US mathematics platform; we kept main problems with a skill tag. It served for the confirmatory test. \emph{Eedi} is the release of the NeurIPS 2020 Education Challenge~\cite{wang2020}: answers of UK pupils to multiple-choice diagnostic questions. We put the challenge's training and test answers back together and drew a random sample of classes; Eedi served for the replication. Both platforms record the class in which a response was given and the problem set (ASSISTments) or quiz (Eedi) it belonged to. Eedi time stamps are rounded to the minute. Answers of one pupil within the same minute are forecast together, and none of them is used for another.

\begin{table}[t]
\centering
\caption{Data sets after preparation.}
\label{tab:data}
\small\setlength{\tabcolsep}{4pt}
\begin{tabular}{@{}lrrr@{}}
\toprule
 & \shortstack[r]{ASSISTments\\2009--10} & \shortstack[r]{ASSISTments\\2012--13} & \shortstack[r]{Eedi\\2018--20} \\
Role in this study & design & confirmation & replication \\
\midrule
Students & 4,217 & 28,998 & 30,001 \\
Classes & 250 & 1,625 & 4,074 \\
Responses & 346,860 & 2,623,624 & 5,005,610 \\
Exercises & 26,688 & 47,124 & 27,106 \\
Skills & 123 & 265 & 314 \\
Share correct & 0.65 & 0.70 & 0.63 \\
TEST students & 422 & 2,900 & 3,001 \\
\bottomrule
\end{tabular}
\end{table}

\begin{figure*}[t]
\centering
\includegraphics[width=\textwidth]{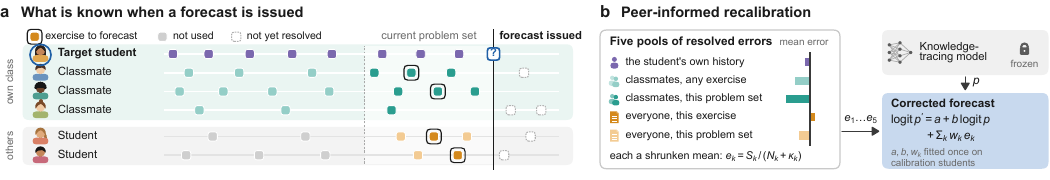}
\Description{Left: timelines of a target student, three classmates and two students of other classes; earlier responses are coloured by the pool they feed, responses after the forecast time are open. Right: a frozen knowledge-tracing model passes its forecast p to a box with the corrected forecast, which also receives the mean errors of five pools.}
\caption{Peer-informed recalibration. (a)~When a forecast is issued, the errors of forecasts already resolved are collected in five pools, coloured as in (b). (b)~Each pool enters as a shrunken mean error; seven coefficients combine them with the forecast of the frozen model. Bar lengths in (b) are illustrative.}
\label{fig:method}
\end{figure*}

\subsection{Students are split, not responses}
Students are assigned to five roles by a salted hash of their identifier: TRAIN (60\%) fits the models, VALIDATION (10\%) selects hyperparameters, CALIBRATION (10\%) fits the recalibration layer, POLICY (10\%) was used with VALIDATION for development, and TEST (10\%) is scored once. A forecast is evaluated for every response except a student's first.

In the main setting only held-out students supply evidence, so at most 40\% of a class contributes. This is conservative: in use, every classmate would. Section~\ref{sec:checks} lifts the restriction.

\subsection{Six model families}
Four models see skills and the student's history but not the identity of the exercise: \emph{PFA}~\cite{pavlik2009}; \emph{PFA + student}, which adds the student's overall counts of correct and incorrect responses; a recurrent model, \emph{GRU}~\cite{cho2014}, in the manner of Deep Knowledge Tracing~\cite{piech2015}; and a self-attentive model, \emph{Attention}~\cite{pandey2019}. Two models also receive the difficulty of the exercise, estimated on TRAIN students: \emph{Logistic + item} and \emph{Item-aware GRU}. Hyperparameters were selected by log loss on VALIDATION students with one fixed seed; two further seeds of the recurrent models changed no conclusion. Neural models were trained with PyTorch~\cite{paszke2019}; logistic models, isotonic maps and the gradient-boosted trees of Section~\ref{sec:checks} come from scikit-learn~\cite{pedregosa2011}.

\subsection{Measures}
Accuracy is the Brier score~\cite{brier1950} averaged within a student and then over students, reported in thousandths (\emph{mB}), and the AUC over all responses. Calibration is measured at three levels. \emph{Responses}: the expected calibration error in ten bins~\cite{naeini2015}, an estimate that depends on the binning~\cite{kumar2019}. \emph{Students}: for student $u$ with responses $i$, forecasts $p_{ui}$ and outcomes $y_{ui}$, the standardized total error
\[ Z_u = \sum_i (y_{ui}-p_{ui}) \Big/ \sqrt{\textstyle\sum_i p_{ui}(1-p_{ui})}. \]
If forecasts are calibrated and errors independent, $Z_u$ has variance one; we report the dispersion $\phi=\overline{Z_u^2}$. \emph{Classes}: the same with sums over all students of a class, and the covariance between the mean errors of two classmates, which is zero when nothing is shared. Intervals are 95\% percentile intervals from 2,000 bootstrap draws of whole schools (ASSISTments) or whole classes (Eedi), which keeps the dependence within clusters intact~\cite{field2007}.

\subsection{Predictions fixed in advance}
The method was designed on ASSISTments 2009--10 and on the development roles of ASSISTments 2012--13. In the spirit of preregistration~\cite{nosek2018}, before any TEST student of 2012--13 was scored we wrote a receipt with the hashes of the code and of the stored forecasts and with 97 directional predictions in 17 families (Table~\ref{tab:predictions}), for example ``the full correction lowers the Brier score of every model; the school-cluster interval excludes zero''. The predictions cover accuracy, the sources of the gain, class-level calibration, delayed and partial evidence, and score bands. Ten of them concern score bands on a fresh cohort of EdNet-KT1~\cite{choi2020}, a platform that records no classes (Section~\ref{sec:bands}). The same was done for Eedi with 76 predictions in 13 families. Analyses that were added after the first confirmation are labelled as such. Code, result tables and both receipts are in the supplementary material.

\section{Calibrated in the Pool, Not in the Class}
\label{sec:problem}
\begin{table*}[t]
\centering
\caption{Held-out TEST students of both platforms, evidence from held-out students only. Brier score averaged over students, in thousandths, with the 95\% interval of its change from a bootstrap of schools (ASSISTments) or classes (Eedi). Covariance: of the mean forecast errors of two classmates, in squared percentage points.}
\label{tab:main}
\small\setlength{\tabcolsep}{3.4pt}
\begin{tabular}{@{}l rlrrrr c rlrrrr@{}}
\toprule
 & \multicolumn{6}{c}{ASSISTments 2012--13} & & \multicolumn{6}{c}{Eedi} \\
\cmidrule(lr){2-7}\cmidrule(l){9-14}
 & \multicolumn{2}{c}{Brier score} & \multicolumn{2}{c}{AUC} & \multicolumn{2}{c}{Covariance} & & \multicolumn{2}{c}{Brier score} & \multicolumn{2}{c}{AUC} & \multicolumn{2}{c}{Covariance} \\
Model & deliv. & change with \pir{} & deliv. & \pir{} & deliv. & \pir{} & & deliv. & change with \pir{} & deliv. & \pir{} & deliv. & \pir{} \\
\midrule
PFA & 200.1 & $-$21.1 [$-$24.8, $-$17.8] & 0.671 & 0.742 & 59.5 & 5.5 &  & 217.4 & $-$28.7 [$-$29.8, $-$27.8] & 0.670 & 0.770 & 102.3 & 8.2 \\
PFA + student & 190.8 & $-$12.8 [$-$15.4, $-$10.6] & 0.697 & 0.744 & 23.0 & 4.6 &  & 202.9 & $-$16.5 [$-$17.1, $-$15.9] & 0.729 & 0.777 & 16.7 & 5.1 \\
GRU & 183.8 & $-$8.8 [$-$10.3, $-$7.3] & 0.715 & 0.753 & 10.9 & 3.7 &  & 200.3 & $-$15.2 [$-$15.8, $-$14.6] & 0.739 & 0.781 & 9.3 & 3.4 \\
Attention & 182.1 & $-$7.9 [$-$9.4, $-$6.5] & 0.728 & 0.760 & 10.9 & 4.0 &  & 199.1 & $-$13.3 [$-$13.8, $-$12.8] & 0.741 & 0.779 & 11.0 & 3.6 \\
\addlinespace[2pt]
Logistic + item & 178.2 & $-$4.2 [$-$5.1, $-$3.3] & 0.748 & 0.759 & 18.8 & 3.3 &  & 186.8 & $-$3.8 [$-$4.2, $-$3.5] & 0.775 & 0.786 & 20.9 & 2.6 \\
Item-aware GRU & 173.0 & $-$2.5 [$-$3.2, $-$1.8] & 0.764 & 0.769 & 7.8 & 2.8 &  & 183.5 & $-$2.3 [$-$2.5, $-$2.0] & 0.785 & 0.791 & 8.5 & 0.8 \\
\bottomrule
\end{tabular}
\end{table*}

\begin{figure*}[t]
\centering
\includegraphics[width=\textwidth]{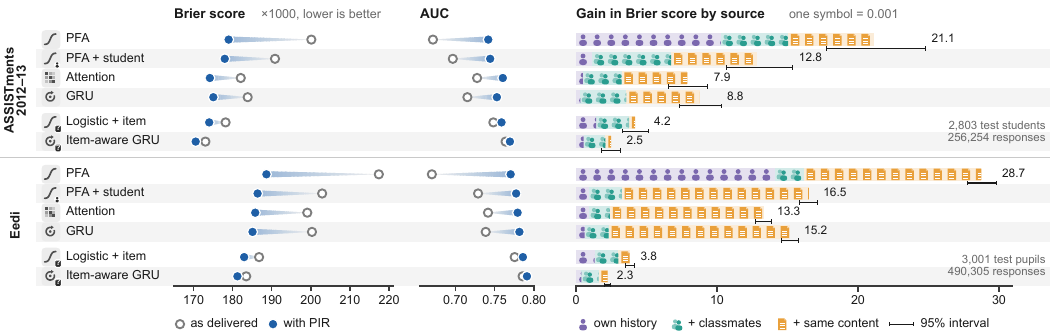}
\Description{A table-like chart with twelve rows, six models on each platform. Each row shows the Brier score and the AUC as delivered and with the correction, and a strip of small pictograms, one per thousandth of Brier score gained: a student for own history, two classmates for the class pools, an exercise sheet for the content pools.}
\caption{Scorecard of the analysis fixed in advance on TEST students of both platforms (only held-out students supply evidence). Left: Brier score and AUC as delivered (open) and with \pir{} (filled), joined by a wedge that widens towards the corrected value. Right: the gain in Brier score, one symbol per thousandth, split by adding own history, classmates and all students on the same content in this order; the last symbol of each source is cut to its exact length. Whiskers: 95\% interval of the total gain (school clusters on ASSISTments, class clusters on Eedi). Model tiles as in Figure~\ref{fig:problem}.}
\label{fig:platforms}
\end{figure*}

On the 2,803 TEST students of ASSISTments 2012--13 with more than one response the pooled calibration error of the six models is between 0.3 and 1.5 percentage points. By the usual standard all six are calibrated.

Per student the picture changes for the simpler models. The dispersion $\phi$ of students' total errors ranges from 1.29 for the item-aware GRU to 4.93 for PFA: a student is systematically over- or under-predicted across a whole year of work.

Per class no model is calibrated. Class-level dispersion lies between 3.0 and 23.1 where 1 is expected. The forecast and the observed percent correct of a class differ by 6.0--10.8 points (root mean square over 547 classes with five or more evaluated students); sampling noise accounts for 4.6--4.9 points. The covariance between the errors of two classmates is positive for every model, with intervals far from zero (Figure~\ref{fig:classes}a). On Eedi the same pattern appears (Section~\ref{sec:eedi}).

The consequence is practical. Any quantity that adds forecasts over a class, such as an expected class score, inherits the shared error at full size, because shared errors do not average out.

\section{Peer-Informed Recalibration}
\label{sec:method}
Let $p$ be the forecast of a frozen model for a response that is about to begin, and $z=\operatorname{logit}p$. Before the response begins, the platform has seen outcomes $y_j$ of earlier responses and the forecasts $p_j$ the same model made for them. \pir{} collects the errors $y_j-p_j$ in five pools (Figure~\ref{fig:method}):
\begin{itemize}\setlength{\itemsep}{1pt}\setlength{\parskip}{0pt}\setlength{\parsep}{0pt}
\item \emph{own}: the student's earlier responses;
\item \emph{class}: classmates, any exercise;
\item \emph{class $\times$ problem set}: classmates on the current problem set;
\item \emph{item}: all students on the current exercise;
\item \emph{problem set}: all students on the current problem set.
\end{itemize}
For pool $k$ with error sum $S_k$ and count $N_k$ the feature is the shrunken mean $e_k=S_k/(N_k+\kappa_k)$, which is zero without evidence and approaches the mean error as evidence accumulates, as in empirical-Bayes estimates of many small means~\cite{efron1975}. The corrected forecast extends logistic recalibration~\cite{cox1958,platt1999} by the pools:
\begin{equation}
\operatorname{logit} p' = a + b\,z + \sum_{k=1}^{5} w_k\,e_k .
\label{eq:pir}
\end{equation}

\begin{table*}[t]
\centering
\caption{What the class pools add when they are entered last, after the student's own history and the content pools: change in Brier score in thousandths with 95\% cluster intervals (TEST students). Held-out evidence: fixed in advance on both platforms. Every classmate and random class: added after the confirmation on ASSISTments, fixed in advance on Eedi.}
\label{tab:class}
\small\setlength{\tabcolsep}{3.4pt}
\begin{tabular}{@{}l llr c llr@{}}
\toprule
 & \multicolumn{3}{c}{ASSISTments 2012--13} & & \multicolumn{3}{c}{Eedi} \\
\cmidrule(lr){2-4}\cmidrule(l){6-8}
Model & held-out evidence & every classmate & random & & held-out evidence & every classmate & random \\
\midrule
PFA & $-$1.31 [$-$1.93, $-$0.77] & $-$1.82 [$-$2.58, $-$1.12] & +0.01 &  & $-$0.94 [$-$1.10, $-$0.76] & $-$1.47 [$-$1.68, $-$1.25] & 0.00 \\
PFA + student & $-$1.73 [$-$2.35, $-$1.14] & $-$2.42 [$-$3.21, $-$1.65] & +0.02 &  & $-$1.04 [$-$1.21, $-$0.88] & $-$1.45 [$-$1.66, $-$1.25] & 0.00 \\
GRU & $-$1.23 [$-$1.78, $-$0.70] & $-$1.75 [$-$2.50, $-$1.06] & 0.00 &  & $-$0.90 [$-$1.06, $-$0.74] & $-$1.32 [$-$1.50, $-$1.13] & 0.00 \\
Attention & $-$1.06 [$-$1.53, $-$0.64] & $-$1.56 [$-$2.26, $-$0.93] & +0.02 &  & $-$0.89 [$-$1.05, $-$0.74] & $-$1.27 [$-$1.47, $-$1.08] & 0.00 \\
\addlinespace[2pt]
Logistic + item & $-$1.48 [$-$2.00, $-$0.98] & $-$1.96 [$-$2.63, $-$1.28] & $-$0.01 &  & $-$1.03 [$-$1.20, $-$0.87] & $-$1.52 [$-$1.74, $-$1.32] & +0.01 \\
Item-aware GRU & $-$0.99 [$-$1.47, $-$0.57] & $-$1.36 [$-$1.99, $-$0.76] & $-$0.01 &  & $-$0.92 [$-$1.08, $-$0.76] & $-$1.32 [$-$1.51, $-$1.13] & +0.01 \\
\bottomrule
\end{tabular}
\end{table*}

\textbf{What counts as evidence.} A response of another student is evidence only if it was complete before the target response began. The target student's own responses never enter a peer pool. Responses of TEST students are never evidence for a student of another role, so nothing fitted depends on TEST outcomes.

\textbf{Fitting.} The seven coefficients $(a,b,w_1,\dots,w_5)$ are fitted by logistic regression on CALIBRATION students, each student weighing the same. Each $\kappa_k$ is chosen from the grid 1, 2, 5, 10, 20, 50 by five-fold cross-validation over CALIBRATION students. Nothing else is tuned, and the same recipe is used for every model and data set.

\textbf{Attribution.} To see where a gain comes from we also fit nested versions: \emph{own history} (the first pool), \emph{+ classmates} (the first three) and the \emph{full} method.

\textbf{Cost.} At run time \pir{} keeps two running numbers per pool and key. It needs the class roster, the forecasts and the scored responses; it does not need gradients, embeddings or retraining, and it can sit behind a model that is only available as a service.

\section{Results}
\label{sec:results}
\subsection{The confirmatory test}
\label{sec:confirm}
All 97 predictions held (Table~\ref{tab:main}; Figure~\ref{fig:platforms}, left). The full correction lowered the Brier score of every model, by 2.5\mB{} for the item-aware GRU and up to 21.1\mB{} for PFA, and every school-cluster interval excludes zero. The same holds for two further training seeds of each recurrent model, which were part of the predictions. The AUC rose by 0.006 to 0.070. Accuracy was not bought with calibration: the pooled calibration error stayed between 0.5 and 1.3 points, and the dispersion of students' total errors fell for every model (for PFA from 4.9 to 1.6).

Two comparisons give the gain a scale. A fixed offset per exercise~\cite{yan2026} lowered the Brier score of the four item-blind models by 3.5--7.5\mB{} but \emph{raised} that of the two item-aware models by 3.6--3.8\mB{}: these models already know how hard an exercise is. \pir{} was more accurate than the fixed offset for all six. Second, corrected simple models overtook deeper models as delivered: corrected PFA beat the GRU by 4.9\mB{}, and the corrected Logistic + item model beat the Attention model by 8.1\mB{}.

\subsection{Where the gain comes from}
\label{sec:sources}
For item-blind models most of the gain comes from the content pools (4.7--6.1\mB{} when added last; Figure~\ref{fig:platforms}, sheets). The results of other students on the same exercise tell these models what they could not know: how hard the exercise is. Item-aware models know it already; for them content pools add 0.40--0.43\mB{} and classmates carry the gain, 1.6--2.3\mB{} on top of the student's own history.

Classmates help every model beyond everything else (Table~\ref{tab:class}). Added last, after own history and content pools, the class pools lower the Brier score by 0.99--1.73\mB{}; the largest upper interval bound is $-$0.57. The help begins when classmates begin. For the 17\% of responses on a problem set that no classmate had touched, the class pools changed the Brier score by $-$0.10 to +0.52\mB{}. Where classmates had already given 15 or more answers on the problem set (67\% of responses) the change was $-$0.99 to $-$0.43\mB{}.

The fitted coefficients tell the same story (Table~\ref{tab:weights}). The item pool has a weight of 4.0--4.1 for the item-blind models and 0.9--1.0 for the item-aware ones. The pool of classmates on the current problem set has 1.9--2.6 for every model. The item-aware GRU, which follows the student through its recurrent state, gives the student's own earlier errors a weight of 0.3, the lowest of the six.

\begin{table}[t]
\centering
\caption{Fitted coefficients of the full layer (Equation~\ref{eq:pir}): slope $b$ and the weights of the five pools. Set: problem set or quiz. Near a forecast of 0.5, a weight of 4 passes the mean error of a pool on in full.}
\label{tab:weights}
\small\setlength{\tabcolsep}{3.6pt}
\begin{tabular}{@{}lrrrrrr@{}}
\toprule
 & & & & class & & \\
 & $b$ & own & class & $\times$ set & item & set \\
\midrule
\multicolumn{7}{@{}l}{\emph{ASSISTments 2012--13}} \\
\quad PFA & 1.00 & 3.3 & $-$0.3 & 2.2 & 4.0 & 0.4 \\
\quad PFA + student & 0.91 & 3.5 & 0.2 & 2.6 & 4.1 & 0.9 \\
\quad GRU & 0.92 & 2.4 & 0.4 & 2.3 & 4.0 & 1.0 \\
\quad Attention & 0.88 & 3.0 & 0.5 & 2.0 & 4.0 & 0.9 \\
\quad Logistic + item & 0.93 & 3.9 & 0.7 & 2.5 & 0.9 & 0.9 \\
\quad Item-aware GRU & 0.93 & 0.3 & 1.2 & 1.9 & 1.0 & 1.2 \\
\addlinespace[3pt]
\multicolumn{7}{@{}l}{\emph{Eedi}} \\
\quad PFA & 0.73 & 3.9 & 0.5 & 1.5 & 4.2 & $-$1.0 \\
\quad PFA + student & 0.87 & 3.7 & 2.2 & 1.5 & 5.1 & $-$0.5 \\
\quad GRU & 0.87 & 2.5 & 2.6 & 1.4 & 5.1 & $-$0.6 \\
\quad Attention & 0.84 & 3.9 & 2.7 & 1.7 & 5.0 & $-$0.6 \\
\quad Logistic + item & 0.96 & 2.7 & 2.0 & 1.9 & 1.7 & 0.2 \\
\quad Item-aware GRU & 0.96 & 1.8 & 2.7 & 1.9 & 1.7 & 0.0 \\
\bottomrule
\end{tabular}
\end{table}

\begin{figure}[t]
\centering
\includegraphics[width=\columnwidth]{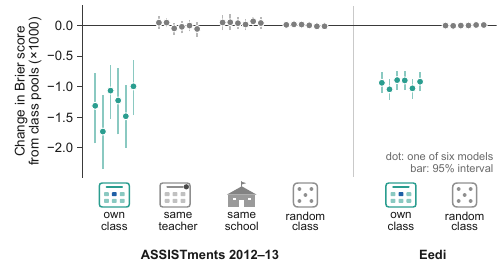}
\Description{Six groups of six dots, one dot per model, each under a small pictogram. Left, ASSISTments 2012--13: the student's own class, another class of the same teacher, a school building, a die. Right, Eedi: the own class and a die. Only the groups of the own class lie clearly below zero.}
\caption{What the class pools add to own history and content pools, with the student's own class and with another class in its place. Left: ASSISTments 2012--13 TEST students, substitutions added after the confirmation, 95\% school-cluster intervals. Right: Eedi TEST pupils, random class fixed in advance, 95\% class-cluster intervals. One dot per model.}
\label{fig:placebo}
\end{figure}

\textbf{Is it the class?} A group effect could be an artefact: any additional pool of students might add information. After the confirmation we therefore gave every class the pools of \emph{another} class and refitted the layer: a class of the same teacher (available for 75\% of classes), a class of the same school (89\%), or a random class. The class gain vanished in all three variants (Figure~\ref{fig:placebo}): it ranged from $-$0.06 to +0.07\mB{} across models and variants, against a gain of 0.99--1.73\mB{} with the student's own class. Classes of the same teacher seldom work on the same problem set at the same time: a class of the same teacher had answered on the current problem set for 15\% of responses, the student's own class for 83\%. And where the substituted class had given 15 or more answers on the problem set, its results still did not help ($-$0.26 to +0.96\mB{}). What transfers between classmates does not transfer between classes of the same teacher.

\subsection{Classes}
\label{sec:class}
\begin{figure*}[t]
\centering
\includegraphics[width=\textwidth]{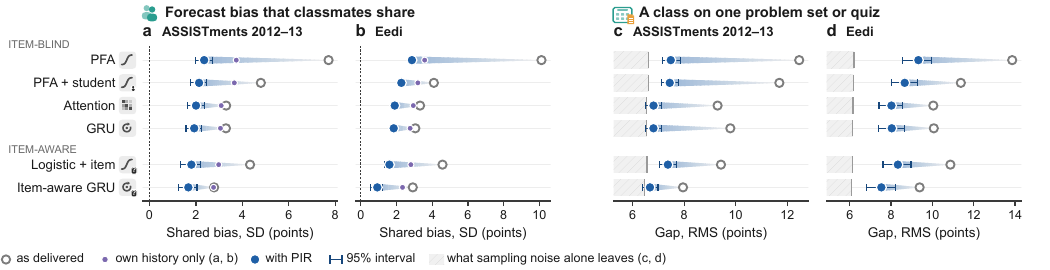}
\Description{Four panels with six model rows each. Left pair: the standard deviation of the forecast bias shared by classmates on two platforms, largest as delivered, smaller with own history, smallest with the full method. Right pair: the gap between forecast and observed percent correct of a class on one assignment, falling from as delivered towards a hatched zone that marks what sampling noise alone leaves.}
\caption{Class-level bias before and after. (a, b)~Standard deviation of the forecast bias that classmates share: the square root of the covariance between the mean errors of two classmates. (c, d)~A class on one problem set or quiz: root mean square gap between the mean forecast and the observed percent correct of its TEST students (added after the confirmation). Hatched: the gap that calibrated forecasts with independent errors would leave. Wedges join the value as delivered (open) to the value with \pir{} (filled); whiskers: 95\% cluster intervals of the corrected values.}
\label{fig:classes}
\end{figure*}

As delivered, the forecast errors of classmates share a component with a standard deviation of 2.8--7.7 percentage points (Figure~\ref{fig:classes}a). Correcting with the student's own history removes 76\% of the covariance for PFA, whose error is mostly a missing student effect, but only 2--14\% for the three neural models. For the item-aware GRU the covariance among classmates is 7.8 squared points as delivered, 7.6 with own history and 2.8 with the full method. Across models the full correction removes 63--91\% of the covariance. Class-level dispersion falls from 3.0--23.1 to 1.8--4.0, and the gap between forecast and observed percent correct of a class from 6.0--10.8 to 5.1--5.9 points, with 4.6--4.9 expected by chance.

The repair is not complete. On ASSISTments the remaining covariance is above zero for all six models. Errors that classmates share on a problem set before any of them has answered cannot be seen in time.

\textbf{A class on one assignment.} The example of the introduction can be checked directly. After the confirmation we compared, for every class and problem set with at least five TEST students and twenty of their responses, the observed percent correct with the mean of the forecasts (Figure~\ref{fig:classes}c, d; 2,259 such pairs on ASSISTments, 807 pairs of class and quiz on Eedi). As delivered the two differ by 8.0--12.5 points on ASSISTments (root mean square), where calibrated forecasts with independent errors would differ by 6.5--7.2. With \pir{} the gap is 6.7--7.5 points against 6.5--6.6 by chance: 75--93\% of the squared gap beyond chance is removed, and no lower interval bound is under 68\%. Correcting with the student's own history alone moves the gap of the three neural models by at most 0.03 points: what is missing is the class. On Eedi the gap falls from 9.4--13.9 to 7.5--9.3 points (6.1--6.2 by chance), which is 56--67\% of the excess.

\subsection{From responses to scores}
\label{sec:bands}
Shared errors matter most where forecasts are added up. As part of the confirmation we forecast a student's score on the next ten exercises with a 90\% band (24,643 such scores of TEST students, 5 models). The band implied by the models' own probabilities covered only 84--88\% of the scores, because errors within a sitting point the same way. A conformal band~\cite{angelopoulos2023,lei2018} fitted on CALIBRATION students restored 90\% coverage. With \pir{} forecasts the conformal band was narrower (5.5--5.7 scores inside the band, against 5.7--6.4) and the error of the score forecast smaller (1.72--1.79 against 1.78--2.00 exercises, root mean square). Ten predictions concerned a fresh cohort of EdNet-KT1, where no classes are recorded and the forecasts were left as delivered: the conformal band covered 92--93\% of 114,119 scores and was narrower than a band around the student's past success rate (5.9--6.5 against 6.8 scores).

\subsection{Attempts to break the result}
\label{sec:checks}
Unless marked as pre-specified, the analyses of this subsection were added after the confirmation. They use the same TEST students; nothing in the method was changed for them.

\textbf{A flexible learner.} The layer is linear in five shrunken means. We gave gradient-boosted trees~\cite{friedman2001} the same inputs with sums and counts separately, fitted on the same CALIBRATION students. The trees were less accurate than the seven coefficients for all six models (+0.69 to +1.39\mB{}). With one tenth of the students for fitting, the simple form is an advantage.

\textbf{Retraining instead of recalibrating.} If peer results carry information, a model could be trained to use them. We retrained the Logistic + item model and an item-embedding GRU with the running peer statistics as additional inputs (counts and difficulty-adjusted success rates of the same five pools; for TRAIN students computed without their own fold). Retraining helped (Table~\ref{tab:retrained}): with held-out evidence the Brier score of the logistic model fell from 178.2 to 175.3\mB{} and that of the GRU from 173.7 to 171.4\mB{}. Recalibrating the frozen models helped more, to 174.0 and 170.7\mB{}. The difference between the two routes is $-$1.3\mB{} (95\% interval $-$1.9 to $-$0.7) for the logistic model and $-$0.7\mB{} ($-$1.2 to $-$0.3) for the GRU; with every classmate as evidence it is $-$1.4 and $-$0.6\mB{}, and all four intervals exclude zero. The retrained models also kept more shared bias: the covariance among classmates was 6.0 and 4.3 squared points, against 3.3 and 2.4 after \pir{}. Applied on top of the retrained models, \pir{} still gained 1.6 and 1.0\mB{}.

\begin{table}[t]
\centering
\caption{Recalibrating a frozen model against retraining it with the peer statistics as inputs (ASSISTments 2012--13 TEST; Brier score in thousandths). Added after the confirmation.}
\label{tab:retrained}
\small\setlength{\tabcolsep}{4pt}
\begin{tabular}{@{}lrrrr@{}}
\toprule
Evidence from & \multicolumn{2}{c}{held-out} & \multicolumn{2}{c}{all students} \\
\cmidrule(lr){2-3}\cmidrule(l){4-5}
 & Brier & AUC & Brier & AUC \\
\midrule
\multicolumn{5}{@{}l}{\emph{Logistic + item}} \\
\quad as delivered & 178.2 & 0.748 & 178.2 & 0.748 \\
\quad + \pir{}, model frozen & 174.0 & 0.759 & 173.1 & 0.760 \\
\quad retrained with peer inputs & 175.3 & 0.757 & 174.5 & 0.758 \\
\quad retrained, then \pir{} & 173.7 & 0.760 & -- & -- \\
\addlinespace[3pt]
\multicolumn{5}{@{}l}{\emph{Item-aware GRU}} \\
\quad as delivered & 173.0 & 0.764 & 173.0 & 0.764 \\
\quad + \pir{}, model frozen & 170.5 & 0.769 & 170.0 & 0.771 \\
\addlinespace[3pt]
\multicolumn{5}{@{}l}{\emph{Item-embedding GRU}} \\
\quad as delivered & 173.7 & 0.763 & 173.7 & 0.763 \\
\quad + \pir{}, model frozen & 170.7 & 0.769 & 170.2 & 0.770 \\
\quad retrained with peer inputs & 171.4 & 0.767 & 170.8 & 0.768 \\
\quad retrained, then \pir{} & 170.4 & 0.769 & -- & -- \\
\bottomrule
\end{tabular}
\end{table}

\begin{figure}[t]
\centering
\includegraphics[width=\columnwidth]{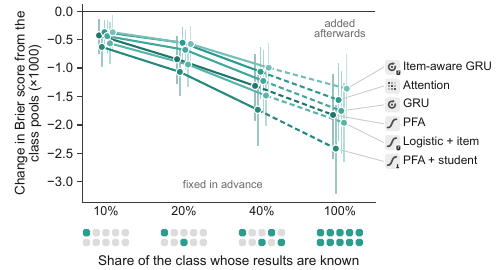}
\Description{Six lines falling from left to right, one per model: the more of the class supplies evidence, from 10 to 100 percent, the more the class pools lower the Brier score. Under each step a row of ten desks shows how many are filled.}
\caption{What the class pools add to own history and content pools, by the share of the class whose results are known (ASSISTments 2012--13 TEST, 95\% school-cluster intervals). 10--40\%: fixed in advance (solid); 100\%: added afterwards (dashed).}
\label{fig:share}
\end{figure}

\textbf{Every classmate.} In the confirmed analysis at most 40\% of a class supplies evidence. A platform would use everyone. To approximate this we produced forecasts for TRAIN students from models that had not seen them (five-fold cross-fitting with the selected hyperparameters) and let all students supply evidence. The gain of the full method grew by a factor of 1.13--1.32 to 3.0--24.0\mB{}, and 68--92\% of the covariance among classmates was removed. Together with the pre-specified runs in which a quarter or a half of the held-out students supplied evidence, this gives four points on a curve (Figure~\ref{fig:share}): what classmates add grows steadily with the share of the class that is visible. With every classmate as evidence the corrected GRU, which does not know the exercise, was as accurate as the item-aware GRU as delivered (difference $-$0.7\mB{}, interval [$-$2.1, +0.6]).

\begin{table*}[t]
\centering
\caption{The predictions fixed in advance, by family, and how many held. Each family holds one prediction per model. Predictions about a difference require a 95\% interval that excludes zero.}
\label{tab:predictions}
\small
\begin{tabular}[t]{@{}>{\raggedright\arraybackslash}p{0.415\textwidth}r@{}}
\toprule
ASSISTments 2012--13 (and EdNet-KT1) & held \\
\midrule
Full correction lowers the Brier score (six models, four further seeds) & 10/10 \\
Full correction raises the AUC & 6/6 \\
Classmates add to own history & 6/6 \\
Classmates add to own history and content pools & 6/6 \\
Full correction beats a fixed offset per exercise & 6/6 \\
Class-level dispersion falls & 6/6 \\
Covariance among classmates falls & 6/6 \\
Evidence delayed to the next day still lowers the Brier score & 6/6 \\
Same-day evidence is worth more than next-day evidence & 6/6 \\
Gain grows with the share of peers who supply evidence & 6/6 \\
Corrected logistic model beats a deeper model as delivered & 3/3 \\
Model's own 90\% score band covers less than 90\% & 5/5 \\
Conformal score band covers at least 89\% & 5/5 \\
Conformal band is narrower with corrected forecasts & 5/5 \\
Corrected score forecast has lower squared error & 5/5 \\
EdNet-KT1: conformal score band covers at least 89\% & 5/5 \\
EdNet-KT1: band narrower than one around the past rate & 5/5 \\
\midrule
All & 97/97 \\
\bottomrule
\end{tabular}
\hfill
\begin{tabular}[t]{@{}>{\raggedright\arraybackslash}p{0.415\textwidth}r@{}}
\toprule
Eedi & held \\
\midrule
Full correction lowers the Brier score & 6/6 \\
Full correction raises the AUC & 6/6 \\
Classmates add to own history & 6/6 \\
Classmates add to own history and content pools & 6/6 \\
Content pools add to class pools (item-blind models) & 4/4 \\
Class-level dispersion falls & 6/6 \\
Covariance among classmates falls by more than half & 6/6 \\
Random class: under a quarter of the true class gain & 6/6 \\
Class pools help after 15 or more answers of classmates & 6/6 \\
Every classmate: full correction lowers the Brier score & 6/6 \\
Every classmate: class gain larger than with held-out evidence & 6/6 \\
Every classmate: covariance falls by more than half & 6/6 \\
Eligible pupils: full correction lowers the Brier score & 6/6 \\
\midrule
All & 76/76 \\
\bottomrule
\end{tabular}
\end{table*}

\textbf{Delayed evidence.} Not every platform scores in real time. In a pre-specified variant, peer results became available only on the following day. The full correction kept 60--83\% of its gain.

\subsection{Replication on a second platform}
\label{sec:eedi}
Eedi differs from ASSISTments in country, age group and task: multiple-choice diagnostic questions in short quizzes. Its classes are small, with a median of 8 pupils of the sample sharing a home class, and 63\% of answers fall into the same minute as another answer of the pupil. Nothing in the method was changed. The quiz takes the place of the problem set; pools, shrinkage grid and fitting rule are those of the confirmation, and the six models were trained by the same procedure. After looking at the development roles we fixed 76 predictions in 13 families (Table~\ref{tab:predictions}), then scored the 3,001 TEST pupils.

All 76 predictions held. With held-out evidence the full correction lowered the Brier score of the six models by 2.3--28.7\mB{} and raised the AUC by 0.006--0.100 (Table~\ref{tab:main}; Figure~\ref{fig:platforms}, right). Classmates added 0.89--1.04\mB{} beyond own history and content pools (Table~\ref{tab:class}). With a random class in place of the pupil's own the change was 0.00 to +0.01\mB{} (Figure~\ref{fig:placebo}, right). With every classmate as evidence the full correction gained 2.9--31.0\mB{}, and classmates added 1.27--1.52\mB{}.

The class-level picture is the same as on ASSISTments (Figure~\ref{fig:classes}b, d). As delivered, classmates share a bias with a standard deviation of 2.9--10.1 points. The full correction removed 64--92\% of the covariance; for the item-aware GRU 0.8 of 8.5 squared points remained. One difference is instructive. On Eedi the class pools helped even on quizzes that no classmate had opened yet ($-$0.58 to $-$0.19\mB{}; interval below zero for all six models): how a class did on earlier quizzes says something about the next one. The fitted layer agrees. For five of the six models the pool of classmates on any exercise has a weight of 2.0--2.7 on Eedi, against at most 1.2 on ASSISTments (Table~\ref{tab:weights}).

\begin{figure}[t]
\centering
\includegraphics[width=\columnwidth]{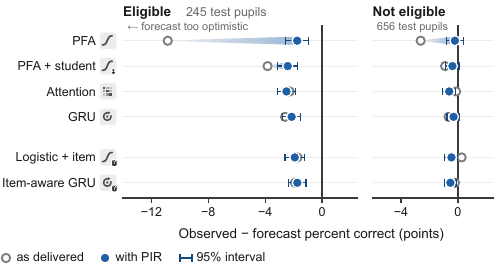}
\Description{Two panels, pupils recorded as eligible for the pupil premium and pupils recorded as not eligible. For six models a wedge from the gap between observed and forecast percent correct as delivered to the gap after the correction; on the left all corrected gaps stay below zero.}
\caption{Observed minus forecast percent correct on Eedi TEST pupils recorded as eligible for the pupil premium, a marker of financial disadvantage, and pupils recorded as not eligible. Negative: the forecasts are too optimistic. Whiskers: 95\% class-cluster intervals after the correction. Both panels share one scale.}
\label{fig:equity}
\end{figure}

\textbf{Who is served?} For part of the pupils the provider records eligibility for the pupil premium, a marker of financial disadvantage in England; among the TEST pupils 245 are recorded as eligible and 656 as not eligible. The prediction fixed in advance held: \pir{} lowered the Brier score of eligible pupils for every model, by 3.2--37.3\mB{}, against 2.0--30.0\mB{} for pupils recorded as not eligible. Calibration is a different matter (Figure~\ref{fig:equity}). As delivered, all six models were too optimistic for eligible pupils, PFA by 10.9 points and the other five by 1.7--3.8. \pir{} removed most of the error of PFA, but under every model an optimism of 1.7--2.5 points remained for eligible pupils, against 0.2--0.6 for the others, and the difference between the two groups excludes zero for all six models. With the development roles added (674 eligible pupils) 1.4--2.2 points remain. Calibration for classes does not imply calibration for groups that cut across classes. Such a group could be given a pool of its own. We did not add one: a pupil's forecast would then depend on a recorded personal attribute, which is a decision for a platform and its schools.

\section{Discussion}
\textbf{Pooled calibration is not enough.} All six models pass the usual reliability check and all six fail it per class, on both platforms. The failure is invisible in the standard evaluation because it cancels: one class is over-predicted, the next under-predicted. We suggest that evaluations of student models report calibration at the level at which forecasts are used. The class-level dispersion $\phi$ and the covariance among classmates need nothing beyond held-out forecasts and a roster.

\textbf{The repair is cheap.} \pir{} adds seven coefficients and five pairs of running sums to a model that stays as it is. It gave more than retraining the model with the same peer information as inputs, and more than a flexible learner on the same inputs. We see two reasons. Forecast errors are a better signal than raw peer outcomes, because the frozen model has already accounted for what is known about each peer. And a layer fitted on students the model has never seen corrects the model's behaviour on new students, which is where it is used.

\textbf{What a platform should expect.} The correction is largest for models that do not know the exercise, and for them a part of it could also be had from a better model. The part that no model in this study had is the class: it added to every model, including the strongest, it disappeared when the class was replaced by another class of the same teacher, and it grew with the share of classmates whose results were available. In use every classmate is visible, so the confirmed gains are lower bounds. The correction starts with the first classmates on a problem set. It cannot help the first students who open one, and it will do little in classes that work at very different times.

\textbf{Limitations.} The outcome is the recorded correctness of a first attempt; we make no claim about mastery or learning, and no intervention was run: whether better-calibrated forecasts improve decisions for students remains to be tested in use. The confirmation on ASSISTments used new students of the school year in which the method was developed, which is why we added a second platform. The analysis with every classmate relies on cross-fitted forecasts for training students and was not specified in advance on ASSISTments. Main results use one training seed per model, and only the gain in accuracy was checked for two further seeds of the recurrent models. The item-embedding GRU that we added as a further base model was not more accurate than the item-aware GRU. Eedi time stamps are rounded to the minute, so the order of answers within a minute is unknown and such answers were forecast together. Demographic attributes exist only on Eedi and only for part of the pupils.

\textbf{Ethics.} \pir{} uses data a platform already holds, the scored responses and the roster, and it uses peers only through sums over a pool. It changes a forecast and does not label a student or a class. The class-level statistics describe errors of a model. They are not a measure of a class or of its teacher and should not be read as one. On Eedi the forecasts of every model, corrected or not, stayed about two points too optimistic for pupils recorded as financially disadvantaged; calibration for such groups has to be monitored separately.

\section{Conclusion}
Forecasts of knowledge-tracing models that are calibrated over all responses are biased for classes. The bias is shared by classmates, visible in their earlier results, and largely removable after training by a correction with seven coefficients. The result held for six model families, in a confirmatory test with predictions fixed in advance and in a replication on a second platform. Reporting class-level calibration, and correcting for it, costs little and makes forecasts fit the unit in which teaching happens.

\label{endofbody}
\bibliographystyle{abbrv}
\bibliography{refs}
\balancecolumns
\end{document}